\documentclass[conference]{IEEEtran}
\IEEEoverridecommandlockouts
\usepackage{cite}
\usepackage{amsmath,amssymb,amsfonts}
\usepackage{algorithmic}
\usepackage{graphicx}
\usepackage{textcomp}
\usepackage{xcolor}
\usepackage{footnote}
\def\BibTeX{{\rm B\kern-.05em{\sc i\kern-.025em b}\kern-.08em
    T\kern-.1667em\lower.7ex\hbox{E}\kern-.125emX}}
\begin{document}

\title{SC-ViT: Semantic Contrast Vision Transformer for Scene Recognition\\
\author{\IEEEauthorblockN{ Jiahui Niu}
\IEEEauthorblockA{\textit{School of Control Science and Engineering} \\
\textit{Shandong University}\\
Jinan, China \\
niujiahui418@mail.sdu.edu.cn}
\and
\IEEEauthorblockN{ Xin Ma\textsuperscript{*}}

\IEEEauthorblockA{\textit{School of Control Science and Engineering} \\
\textit{Shandong University}\\
Jinan, China \\
maxin@sdu.edu.cn}
\and
\IEEEauthorblockN{ Rui Li\textsuperscript{*}}
\IEEEauthorblockA{\textit{Inspur Academy of } \\
\textit{Science and Technology}\\
Jinan, China \\
lirui01@inspur.com}
\thanks{
This work was jointly supported by the Key Development Program for Basic Research of Shandong Province under Grant Number: ZR2019ZD07; The National Natural Science Foundation of China-Regional Innovation Development Joint Fund Project under Grant Number: U21A20486; The Fundamental Research Funds for the Central Universities under Grant Number: 2022JC011. }
 }

 
 }
\maketitle

\makeatletter
\renewcommand\footnoterule{%
  \kern-3\p@
  \hrule width \columnwidth
  \kern2.6\p@}
\makeatother

\begin{abstract}
  Scene recognition remains a challenging task in image recognition. Despite the remarkable advances made by deep learning, especially with the emergence of Convolutional Neural Networks (CNNs), scene recognition continues to face unresolved issues. Due to high complexity of scene images, merely identifying several objects in the image is insufficient for obtaining accurate results. Furthermore, the wide range of scene categories makes single-modality learning susceptible to confusion. To address these challenges, we propose an end-to-end multimodal network, SC-ViT, based on the Vision Transformer (ViT). Leveraging the powerful self-attention mechanism, our model captures visual and contextual cues from both RGB images and semantic information. The semantic information is derived through semantic segmentation, encompassing object category information and spatial layout within the scene. Combining semantic information with RGB images results in a comprehensive representation of the scene. Specifically, we utilize two branches, each equipped with self-attention mechanisms but with different structures, to extract features from RGB images and semantic information. Through a contrastive learning framework, SC-ViT aligns the feature representations of RGB and semantic modalities, enhancing their consistency and discriminative power to express the scene. Experimental evaluations on the MIT Indoor67 and SUN397 datasets demonstrate that SC-ViT outperforms state-of-the-art methods, achieving significant improvements in scene recognition.
\end{abstract}


\section{Introduction}
\begin{figure}[t]
  \centering
  \includegraphics[width=0.45\textwidth]{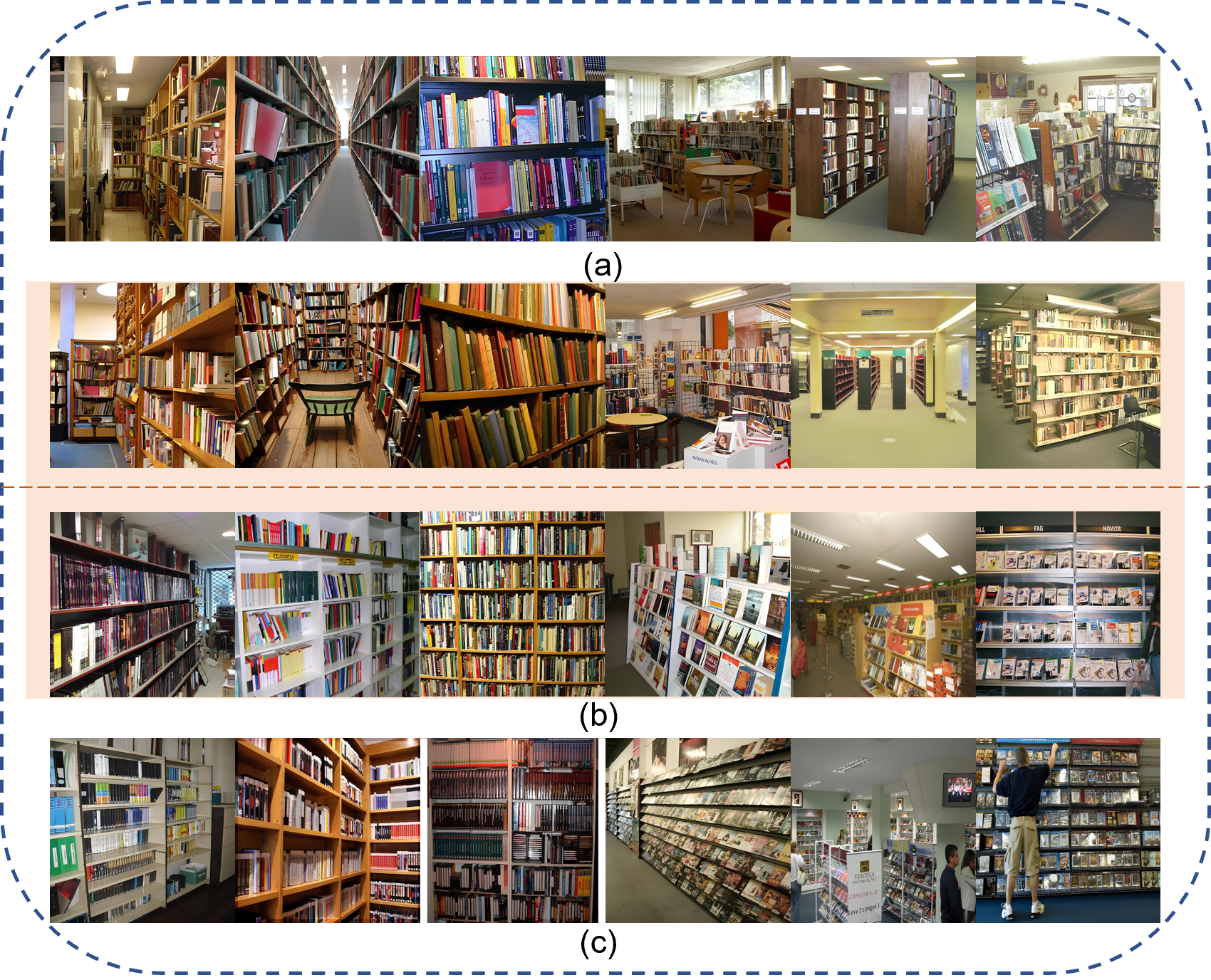}
  \caption{Example images from the MIT Indoor67 dataset.(a) Library.(b) Bookstore.(c) Video store.}
  \label{fig:mit}
\end{figure}

  Scene recognition is a fundamental task in computer vision and has acquired significant attention due to its applications in various fields, such as autonomous driving\cite{autopilot} and robotics\cite{robot_applications}. However, scene recognition poses more challenges than general object recognition tasks, primarily due to the abstract representations within scene images. In the current era, the growing diversity of scene types has intensified the complexity of the recognition process. Common challenges in large-scale datasets include high inter-class similarity, variations in scale and viewpoint, among other factors. As illustrated in Fig. \ref{fig:mit}, the images depicting a library, bookstore, and video store exhibit shared layouts in both the upper and lower sections, respectively. Moreover, these three categories also feature objects with analogous shapes. These challenges hinder achieving comparable performance to other visual tasks, even when leveraging powerful Convolutional Neural Networks (CNN) models.

\par
CNNs excel at local feature extraction, but they are less proficient at establishing relationships from local regions to global contexts. Consequently, it is challenging for CNNs to fully consider the correlation information in complex scene images. In contrast, the Transformer\cite{transformer} provides a direct solution for capturing long-range global relationships through the self-attention mechanism. Therefore, we have decided to employ the Transformer as the backbone in this work. We utilized a pre-trained ViT\cite{ViT} from ImageNet\cite{ImageNet} for scene recognition. However, this approach does not fully exploit the vision transformers' potential. To enhance model performance, typical approaches have focused on increasing network depth and size, as observed in models like BERT\cite{bert} and GPT\cite{GPT1}. Nevertheless, this method imposes higher hardware requirements; fortunately, it is not the only available approach.

\par
Multi-angle multimodal feature extraction and fusion are currently mainstream approaches used to enhance model capabilities. Whether processing and fusing scene images from different angles or incorporating them with other modalities, these methodologies have achieved notable accomplishments\cite{duojiaodu,Smith}. From this perspective, semantic segmentation can provide semantic information about object categories within a scene and represent their spatial relationships. Consequently, we integrate semantic information with the RGB image for multimodal scene learning.
\begin{figure}[t]
        \centering
        \includegraphics[width=0.4\textwidth]{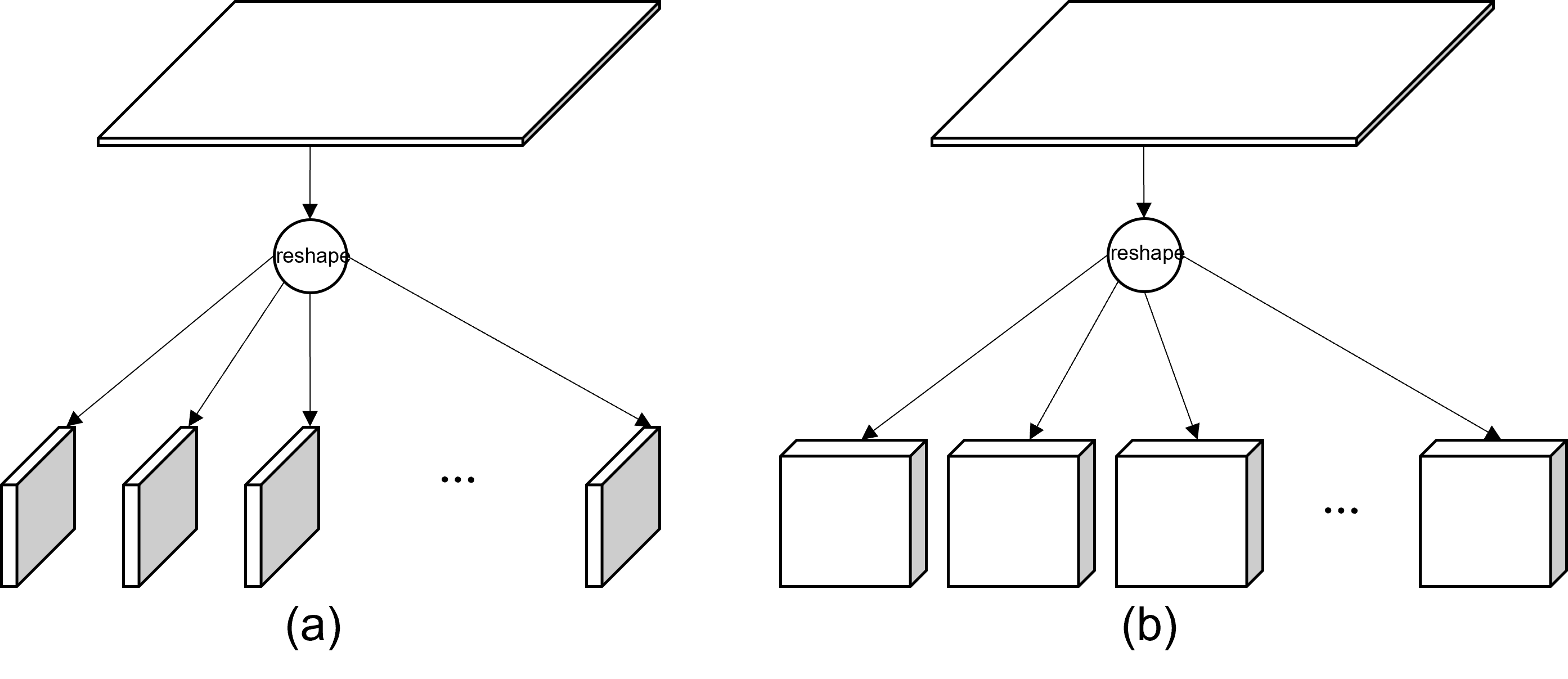}
        \caption{Different ways to reshape 1D tokens to 2D maps.(a) pvt, p2t, cvt. (b) Our proposed.}
        \label{fig:cffn}
\end{figure}
\par
However, achieving proficient outcomes in multimodal learning presents certain challenges. Taking this paper as an example, the original image and semantic information modalities require different feature extraction networks. Nonetheless, the flow of features is constrained to a similar or identical form to facilitate complementarity and fusion.

\par
We employ tokens from the Transformer as the common feature representation for both RGB and semantic information.
Additionally, when dealing with semantic information modality that requires more spatial prior knowledge, we flexibly integrate convolutional structures into the traditional transformer blocks.
We replace the linear layers in the FFN with a deep convolutional layer, a strategy also observed in \cite{pvt_v2,p2t,cvt}.
However, our 2D token maps are directly recovered from patch tokens. 
To illustrate the difference between our approach and the others, we provide a simple example, as shown in Fig. \ref{fig:cffn}(a)(b). 
With an input image size of 224$\times$224$\times$3 and an embedding layer of size 16, we generate tokens of size 197$\times$768. 
The CVT\cite{cvt} separates the class token and restores the remaining tokens as a 768$\times$14$\times$14 convolutional feature map. 
In contrast, our approach does not require class token separation and directly reshapes all tokens as a 591$\times$16$\times$16 token map.
\par
Multimodal learning begins with the effectively extraction of features from various sources. However, aligning and merging this diverse information is crucial for achieving a combined effect greater than the sum of its parts\cite{ALBEF,CLIP,vilt,CoCa}.
To address the challenge of high interclass similarities in scene recognition, we leverage contrastive learning for alignment and fusion. 
Through extensive experimentation, we validate that the image modality plays a dominant role. 
Meanwhile, we emphasize the joint optimization feature representation and classification representation, optimizing both feature tokens and class token.
\par
In summary, our work aims to construct an effective network for multimodal feature extraction and relationship modeling in scene recognition. 
By utilizing the alignment and fusion paradigm to project features from multiple modalities into a unified semantic space, 
we achieve high-integrity feature representations and spatial information.
\par
The main contributions of this article can be summarized as follows.
\par
1)	We propose an end-to-end trainable model for scene recognition that fusions multiple modalities to create a more accurate representation of scene information.
\par
2)	For semantic representation, we specifically incorporate convolutional structures into the transformer block, introducing inductive biases and reducing the model's parameter size.
\par
3)	 We introduce a novel approach to align and fuse modalities with the aid of contrastive learning.
\par
4)	We validate the effectiveness of the proposed method demonstrating state-of-the-art results on the MIT Indoor67\cite{mit67} and SUN 397\cite{sun397} datasets.

\section{Related Works}

\subsection{Scene Recognition}
Scene recognition traditionally relying on two main approaches: handcrafted algorithms and deep learning, primarily based on CNNs. 
While handcrafted algorithms remain relevant, CNNs have demonstrated superior feature extraction capabilities.
Since AlexNet's breakthrough in 2012\cite{Alexnet}, CNNs have exhibited robust performance and made significant contributions to scene recognition.
However, they still fall short in comparison to other vision tasks. 
Similar to the initial setbacks of handcrafted algorithms, the simple extraction of low-level features proves insufficient for high-level semantic tasks such as scene recognition. 
Researchers have to explore improved ways to represent scenes.
Among them, there is a standout focus on transforming complex images into relatively sparse representations.
Khan et al.\cite{Khan} used the bag-of-words model and created a basic dictionary, 
representing the image with a sparse matrix based on the dictionary. 
Meanwhile, Chen et al.\cite{Chen} emphasized the importance of spatial layout and relationships among regions with high response values in feature maps. 
Smith et al.\cite{Smith} proposed a model stemmed from NetVLAD\cite{NetVLAD} to extract appearance-invariant region features. 

\par
Aligned with this objective, our endeavor is to utilize advanced feature inputs that transcending the confines of texture and color. 
However, solely identifying certain object regions may lead to information loss, and expanding the relationships among objects often results in intricate designs. 
Inspired by \cite{Semantic-aware}, we believe that semantic segmentation can better fulfill this task. 
Nevertheless, current semantic segmentation methods often lack insufficient coverage of categories and may not be sensitive to detecting small objects. 
Hence, we have also incorporated RGB images to complement the semantic information.
However, compared to previous approaches\cite{Semantic-aware}, we employ more effective feature extraction methods and propose a contrastive module to increase intra-class differences.

\begin{figure*}[t]
  \centering
  \includegraphics[width=1.0\textwidth]{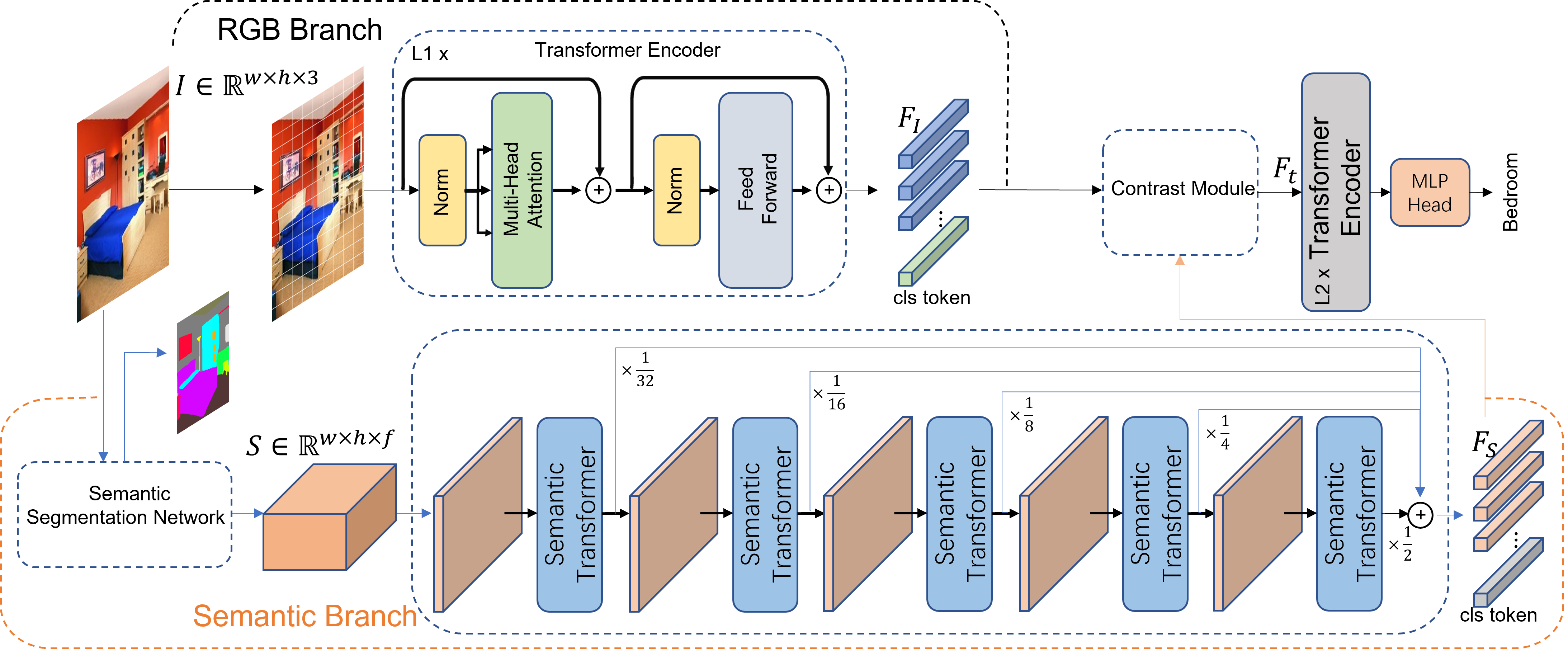}
  \caption{An overview of our model. The model mainly consists of RGB Branch, Semantic Branch and Contrast Module.}
  \label{fig:scvit}
\end{figure*}
\par
Self-attention mechanism provides Vision Transformers with an advantage over CNNs in modeling global relationships, 
aligning well with the requisites of scene recognition.
As a result, researchers have increasingly turned to Vision Transformers for scene recognition, particularly in the remote sensing field. 
Bazi et al.\cite{Bazi} evaluated the performance of ViT and proposed a simple model compression solution. 
Zhang et al.\cite{Zhang} embedded the transformer encoder into ResNet-50\cite{resnet} and replaced the standard bottleneck with their proposed MHSA-Bottleneck. 
Deng et al.\cite{Deng} leveraged both CNN and ViT branches to extract local structures and global information.

\par

While ViT demonstrates robust learning abilities, its intricate architecture and substantial training expenses limit its effectiveness with smaller datasets. A prevalent strategy involves initializing the network with pre-trained weights and conducting fine-tuning procedures to bolster the network's performance.
Despite leveraging pre-trained ViT, we have not achieved favorable outcomes concerning semantic information.
Semantic information lacks texture details, and primarily focuses on category information and local contours. 
In contrast to transformer, convolution exhibits super local feature extraction ability. 
Comprehensively, we have decided to replace the linear layers in the feed-forward network with convolutional structures for semantic feature extraction.

\subsection{Semantic Segmentation-Based Modeling}
Semantic segmentation involves the task of classifying each pixel in a given image, and has found widespread applications in various fields.
Guo et al.\cite{semantic-path} conducted semantic segmentation of road contours in the spatiotemporal domain. 
Sarma et al.\cite{semantic-gesture} incorporated the perceptual results of semantic segmentation into the classification task.  
Semantic segmentation also has emerged as a valuable asset in advancing scene recognition. 
SASceneNet\cite{Semantic-aware} leveraged context information generated from semantic segmentation to gate features from the RGB image. 
SpaCoNet\cite{song2023semantic} adopted semantic segmentation to model the spatial and 
co-occurrence relationships among objects.
In our approach, we also employ a semantic segmentation model to capture the semantic information in the scene. 
However, unlike previous methods, we take both semantic information and RGB images as inputs, enhancing their compatibility and complementarity through alignment and fusion.

\subsection{Contrastive Learning-Based Fusing}
Contrastive learning is a self-supervised learning method, 
that minics the process of adapting to the diversity among samples in the dataset. The goal is to bring similar samples closer together while gradually separating dissimilar ones.
This method involves constructing positive and negative sample pairs, 
with the aim of increasing the difference between negative pairs and enhancing the similarity between positive pairs. 

To facilitate alignment and fusion between text and image modalities, ALBEF\cite{ALBEF} and CoCa\cite{CoCa} introduced contrastive learning. 
They regarded the corresponding text and image as positive pairs while the remaining samples in the batch serve as negative examples. 
In our work, we expand the application of contrastive learning to align and fuse the image and semantic features, 
enabling a more consistent representation of scene information. 
Diverging from previous alignment methods used in image and text, 
we carefully consider the dominant role of RGB in comparison to semantic information. 
Furthermore, we reassess alignment from feature representations and classification tokens, leading to a more comprehensive alignment.

\section{Proposed Method}

In this section, we first provide an overview of our SC-ViT networks. 
Following that, we delve into the detailed architecture of the two branches, 
along with the contrast module, offering a comprehensive understanding of their design.
\subsection{Overview}

The scene information exhibits high abstraction and a lack of clear inter-class differences. 
Existing networks struggle to effectively extract features from a single modality to precisely  construct scene representations.
Therefore, we design two encoder networks, a contrastive module, and a decoder network for multimodal learning.
\par
The proposed network is presented in Fig. \ref{fig:scvit}. The RGB image undergoes processing through two distinct branches.
In the RGB branch, the image $I\in\mathbb{R}^{w \times h \times 3} $ is initially passed through a patch embedding module. 
This module divides the image into $\frac{h}{16} \times \frac{w}{16}$ patches, flattens them, adds a classification token, and ultimately produces a tensor $M$. 
$M$ is then input to the L1-layer transformer encoder to obtain feature tensor $F_{I}$.
In the semantic branch, the process begins with the semantic segmentation module, generating a tensor $S \in\mathbb{R}^{h\times w\times f}$ where $f$ represents the number of object categories. 
Similarly, patch embedding is applied to the semantic tensor, yielding a tensor $E$. $E$ is then encoded by a 5-layer dense connected semantic encoder,
and the weighted sum of the outputs from the 5-layer network is used as the feature tensor $F_{S}$.
The tensors $F_{I}$ and $F_{S}$ are fused in the contrast module, resulting in the final feature tensor $F_{t}$. 
$F_{t}$ traverses the L2-layer transformer encoder, and the classification token is fed into an MLP (Multi-Layer Perceptron) to obtain the classification result.

\subsection{RGB Branch and Decoder}
The RGB branch incorporates the initial L1 layers of a pre-trained Vision Transformer(ViT). 
The remaining L2 layers function as the decoder, constituting a comprehensive ViT architecture.
Leveraging the superior performance of the pre-trained ViT, we observe that a 12-layer structure is effective in extracting information from complex scene images. 
This design enhances feature extraction capabilities without necessitating an expansion in network size .

\subsection{Semantic Branch}
\begin{figure}[t]
        \centering
        \includegraphics[width=0.4\textwidth]{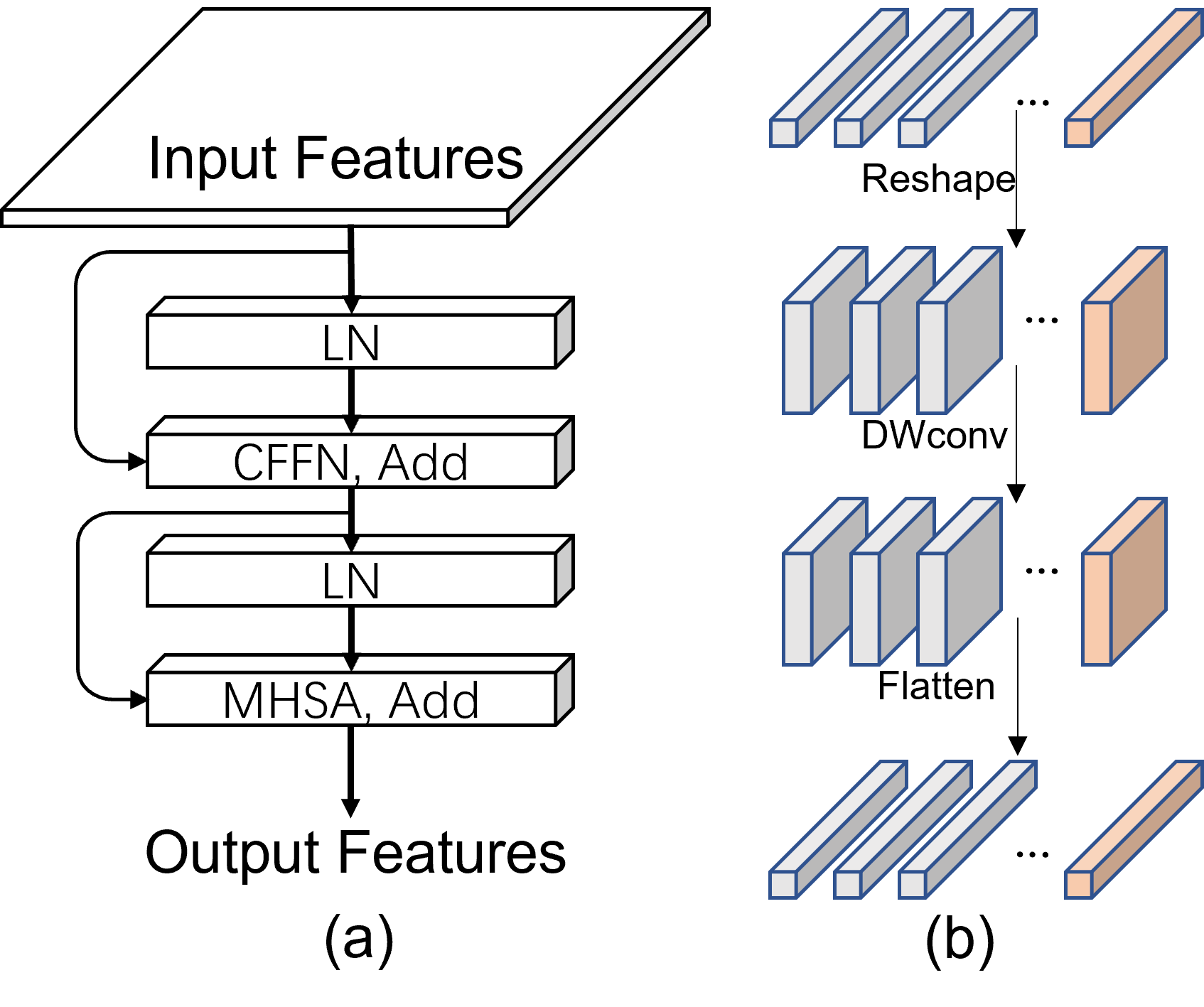}
        \caption{Illustration of Semantic Transformer.(a) The brief structure of Semantic Transformer. (b) The detailed structure of the CFFN.}
        \label{fig:st}
\end{figure}
Thanks to the semantic segmentation results of \cite{song2023srrm,song2023semantic,song2023semanticembedded,song2023interobject}, we have also incorporated ViT-Adapter\cite{vit-Adapter} as the semantic segmentation network with frozen weights. 
The input image $I \in \mathbb{R}^{H \times W \times 3}$ is using the  pre-trained ViT-Adapter on ADE20K\cite{ADE20k}, 
resulting in the generation of a semantic segmentation score map $S \in \mathbb{R}^{H \times W \times F}$
(where $F$ represents the number of object categories defined by ADE20k).

We use the semantic transformer to process the score map. 
Since semantic information lacks texture information, we choose a convolutional structure. 
We replace the feed-forward network with the convolution feed-forward network (CFFN) and train the network from scratch.
The structure of the semantic transformer is illustrated in Fig. \ref{fig:st}(a). 
The input undergoes layer normalization initially, followed by entry into the CFFN for feature extraction. 
The output is then combined with the residual identity. 
The same process is repeated in the subsequent section, with the only variation being the replacement of CFFN with MHSA. The aforementioned process can be expressed as follows, 
\begin{equation}    
       X_{c} = X+CFFN(LayerNorm(X))
        \label{eqno1}
\end{equation}
\begin{equation}
       X_{out} = X_{c}+MHSA(LayerNorm(X_{c}))
        \label{eqnoout}
\end{equation}
where $X$, $X_{c}$, $X_{out}$ represent the input, the output of CFFN, and the output of the semantic transformer block, respectively.

In addition to incorporating CFFN, another notable difference between our approach and the traditional transformer block lies in the arrangement of the FFN and MHSA. 
We interchange the positions of MHSA and FFN to avoid breaking down the local features of semantic information.

\subsubsection{Convolution Feed-Forward Network}
Here, we provide a detailed description of our CFFN. Its architecture is illustrated in Fig. \ref{fig:st}(b). 
As we require feature extraction with convolution, we transformer the 1D token $X$ into a 2D feature map $X^{m}$:
\begin{equation}
        X^{m}=Token2Map(X)
        \label{eqno2}
\end{equation}
where $Token2Map(\cdot)$ reshapes the 1D token to a 2D feature map. 
In contrast to previous methodologies\cite{pvt_v2,p2t,cvt}, our approach involves directly reshaping 1D tokens into 2D maps, thereby simplifying the extraction of powerful features.
Subsequently, we apply convolutional operations to $X^m$, 
\begin{equation}
        X_{DW}^{out} = Act(DWConv(X^m))
        \label{eqno3}
\end{equation}
where $Act(\cdot)$ is the nonlinear activation function,$DWConv(\cdot)$ indicates the depth-wise convolution.

The Inverted Bottleneck Block (IRB) introduced by MobileNet\cite{mobilenets} has served as a source of inspiration for numerous networks. 
However, we have opted for using depth-wise convolution as the fundamental unit for two reasons. Firstly, it reduces computational load, 
and secondly, it aligns more seamlessly with the transformer's processing of semantic information. 
In depth-wise convolution, there is no interaction between channels, necessitating a pointwise convolution alongside it. 
However, the self-attention mechanism involves the interaction of information from different positions. 
Hence, we view the combination of the feed-forward network and self-attention mechanism as a holistic approach. 
The effectiveness of this architectural configuration is validated in our ablation experiments.

Finally, we convert $X_{DW}^{out}$ into a 1D token to serve as the input for MSHA:
\begin{equation}
        C = Map2Token(X_{DW}^{out})
        \label{eqno4}
\end{equation}

where $Map2Token(\cdot)$ is the operation that stretch the 2D feature map into 1D. $C$ is the output of CFFN, with the same shape as $X$. 

\subsubsection{Multi-Head Self-Attention}
Multi-Head Self-Attention is tasked with establishing the relationship among various areas. 
"Multi-Head" signifies the iterative execution of the self-attention process. Therefore, we focus primarily on providing a comprehensive explanation of the self-attention mechanism, 
which involves three intermediate tensors: query, key, and value, denoted as $Q$, $K$, and $V$, respectively. The generation of these tensors is as follows:
\begin{equation}
        (Q, K, V) = (X_{c}W^{q}, X_{c}W^{k}, X_{c}W^{v})
        \label{eqno5}
\end{equation}
where $X_{c}$ is the input, $W^{q}$, $W^{k}$, $W^{v}$ represent the trainable matrices of fully connected layer for yielding $Q$, $K$, $V$.

The dot product is computed between the query with the key, and followed by the application of the softmax function to normalize the result, yielding scores for each position. 
The value is then multiplied by the score matrix to obtain the self-attention result. 
The calculation can be formulated as below:
\begin{equation}
        A = Softmax\left(\frac{Q\times K^T}{\sqrt{d_K} } \right) \times V
        \label{eqno6}
\end{equation}
where $d_K$ represents the channel dimension of $K$, and it can be seen as a normalization parameter to ensure gradient stability.

\subsection{Contrast Module}
In a multi-modal multi-branch network, training the model is crucial to train the model not only for achieving accurate recognition but also for ensuring correct alignment of each modality. 
By introducing contrastive loss, we can effectively align different modalities of the same sample and create coherent representations across modalities. 
The calculation process of contrastive loss can be represented as follows:
\begin{equation}
        \mathcal{L}_{token} = -\frac{1}{N}  \sum_{i}^{N}\log \frac{\exp \left(x_{i}^{T}y_i/ \tau_{1} \right) }{\sum_{j=1}^{N}\exp\left(x_{i}^{T}y_j/ \tau_{1} \right)  }    \\
        \label{eqno7}
\end{equation}
\begin{equation}
       \mathcal{L}_{ft} = -\frac{1}{N} \sum_{i}^{N}\log \frac{\exp \left(m_{i}^{T}n_i/ \tau_{2} \right) }{\sum_{j=1}^{N}\exp\left(m_{i}^{T}n_j/ \tau_{2} \right)  }   \\
        \label{eqnoft}
\end{equation}
where $x_i$ is the class token of the image in the $i$-th pair, and $y_j$ is the class token of the semantic information in the $j$-th pair, while $m_i$ is the feature embedding of the image in the $i$-th pair and $n_j$ is the feature embedding of the semantic information in the $j$-th pair, respectively. 
$N$ is the batch size, and $\tau_{1}$ and $\tau_{2}$ are the temperatures used to scale the logits. 
$\mathcal{L}_{token}$ represents the loss incurred during the alignment of class tokens, while $\mathcal{L}_{ft}$ corresponds to the loss associated with feature tokens.

The combination of two loss functions serves as the contrastive loss $\mathcal{L}_{Con}$, 
allowing us to collectively adjust the scene feature vectors and class labels. 
\begin{equation}
        \mathcal{L}_{Con} = \alpha \cdot \mathcal{L}_{token} + \beta \cdot  \mathcal{L}_{ft} \\
        \label{eqno8}
\end{equation}
The total loss function of the model, $\mathcal{L}_{total}$, consists of the contrastive loss and the classification loss, $\mathcal{L}_{Cls}$. 
\begin{equation}
        \mathcal{L}_{total} = \lambda_{con} \cdot \mathcal{L}_{Con} + \lambda_{Cls} \cdot  \mathcal{L}_{Cls}
        \label{eqno9}
\end{equation}
In contrast to prior cross-modal alignment approaches that focused on bidirectional alignment between textual and visual elements, we extensively examines and analyzes the intricate relationship between images and semantic information.
As the semantic information is derived from the image, we find that aligning the image to the semantic modality alone is more suitable for our task.

We leverage a summation operation to fuse information from two aligned tensors. 
\begin{equation}
        F_t=F_I+F_S
        \label{eqno10}
\end{equation}
where $F_I$ and $F_S$ are the aligned tensors from image and semantic information, respectively. $F_t$ is the output of the contrast module.
This operation selectively amplifies response values in informative regions while diminishing their significance in irrelevant areas.
By fusing the virtuous representations from both modalities, the fused vector $F_t$ captures a more comprehensive and enriched depiction of the scene, 
thereby enhancing the input quality for subsequent classification tasks.
\begin{table*}[th]
        \caption{Accuracy on the MIT Indoor67 and Sun397 Datasets.}
        \begin{center}
                \begin{tabular}{cccc}
                        \hline
                        $\textbf{Method}$   & $\textbf{backbone}$  &  $\textbf{MIT Indoor67 Accuracy($\%$)}$  & $\textbf{SUN397 Accuracy($\%$)}$\\  
                        \hline
                        Baseline(RGB) & ViT-Base & 86.49 & 75.46\\
                        Baseline(Semantic) & ViT-Base & 69.85 & 50.14  \\
                        \hline
                        Hybrid CNNS\cite{Hybrid}  & VGG  & 82.24  & 64.53 \\ 
                        SDO (1 scale)\cite{SDO}& VGG  & 83.98  & 66.98 \\
                        VSAD\cite{VSAD}         & VGG  & 86.20  & 73.00 \\
                        SDO (9 scale)\cite{SDO}& VGG  & 86.76  & 73.41 \\
                        MFAFSNet\cite{MFAFSNet}     & ResNet 50 & 88.06 & 73.35 \\
                        SASceneNet(Dual-branch)\cite{Semantic-aware}&  ResNet 50 & 87.10 & 74.04 \\
                        MRNet\cite{duojiaodu}        & ResNet 50 & 88.08 & 73.98 \\ 
                        CSRRM(Dual-branch)\cite{song2023srrm}    &  ResNet 50  & 88.73 & - \\
                        \hline
                        SC-ViT       & ViT-Base & $\textbf{90.60}$ & $\textbf{77.79}$ \\
                        \hline
                \end{tabular}
        \end{center}
        \label{table1}
\end{table*}
\section{Experiments}
In this section, we evaluate the effectiveness of our proposed SC-ViT model on the widely used MIT Indoor67 and SUN397 datasets. 
We provide a brief overview of these datasets and present the results achieved on them. 
Furthmore, we conduct several ablation experiments to gain insights into the specific structure of SC-ViT.
\subsection{Datasets}
MIT Indoor67 consists of 67 indoor scene categories with a total of 15,620 images. Each category has a minimum of 100 images. Following the standard evaluation protocol, we select 100 images per category, with 80 images used for training and 20 images reserved for testing.

SUN397 consists of 397 scene categories, including both outdoor and indoor scenes, with a total of 108,754 images. Each category has a minimum of 100 images. Following the original evaluation methodology, we select 50 images per category for training and 50 images for testing.
\subsection{Implementation Details}
We resize the RGB images to 224x224 as the input to SC-ViT. 
Consequently, the size of tokens generated by the network is 197x768, and the restored map size is 16x16. 
We opt for have 6 layers for both the RGB branch and the decoder. 
The semantic segmentation network is pretrained with 150 object categories. 
The convolution operation used in the CFFN is a 3x3 deepwise convolution, followed by a ReLU non-linear activation function. 
In the contrast module, the values of $\alpha $ and $\beta $ are set to 0.5 and 0.5 each, while $\lambda _{con}$ and $\lambda _{cls}$ are set to 1.0 and 1.0 each.

We train the entire two-branch network as an end-to-end model. 
The parameter settings during the training process are as follows: the number of the epochs is 30, the batch size is 32, and the initial learning rate is 0.0005 and decays every 10 epochs.
For data augmentation, we use regular random crop, horizontal flipping, Gaussian blur, contrast normalization, Gaussian noise and bright changes for the RGB image. For the semantic information, we adopt horizontal flipping and regular random crop.

\subsection{Results and Comparison with State-of-the-art Methods}
We evaluated SC-ViT on the MIT Indoor67 and SUN397 datasets, both of which are widely used and encompass a diverse range of indoor and outdoor scenes, allowing for a comprehensive assessment of the model's performance.

The comparison results for the MIT Indoor67 and SUN397 datasets are presented in Table \ref{table1}.
Our chosen backbone ViT baseline outperforms previous models such as Hybrid CNNS and VSAD in scene recognition tasks, but falls short of the performance achieved by newer CNN-based models. 
When using semantic information as input for the ViT-based model, the results were notably unsatisfactory, indicating that the currently available extracted semantic information alone is insufficient for scene recognition. 
However, our proposed SC-ViT demonstrates promising improvements over the baseline. We achieved a 4.11$\%$ improvement on the MIT Indoor67 dataset, and a 2.33$\%$ improvement on the SUN397 dataset, surpassing the comparison models. While \cite{Semantic-aware,song2023srrm} also explored dual-branch multimodal learning using semantic information, 
our feature extraction and fusion approach based on ViT proved to be more effective.
MRNet\cite{duojiaodu} adopted a comprehensive and detailed feature extraction approach but did not yield significant improvement. 
DPP-Net-101\cite{DPP} has demonstrated impressive performance on these datasets in recent years. 
However, it is important to note that DPP-Net-101 was pretrained on the Place365 Challenge dataset, containing 8 million scene images, and then further fine-tuned classifier. 
In contrast, our approach involves training the entire network from scratch, with only the RGB Branch and Decoder utilizing a widely used ImageNet-1K pretrained weights as initial weights. 
Therefore, direct comparisons between our approach and DPP-Net-101 may not be entirely meaningful.

Overall, the comparative analysis presented in Table \ref{table1} validates the state-of-the-art performance of our proposed SC-ViT model in scene recognition tasks.

\begin{figure*}[t]
  \centering
  \includegraphics[width=1.0\textwidth]{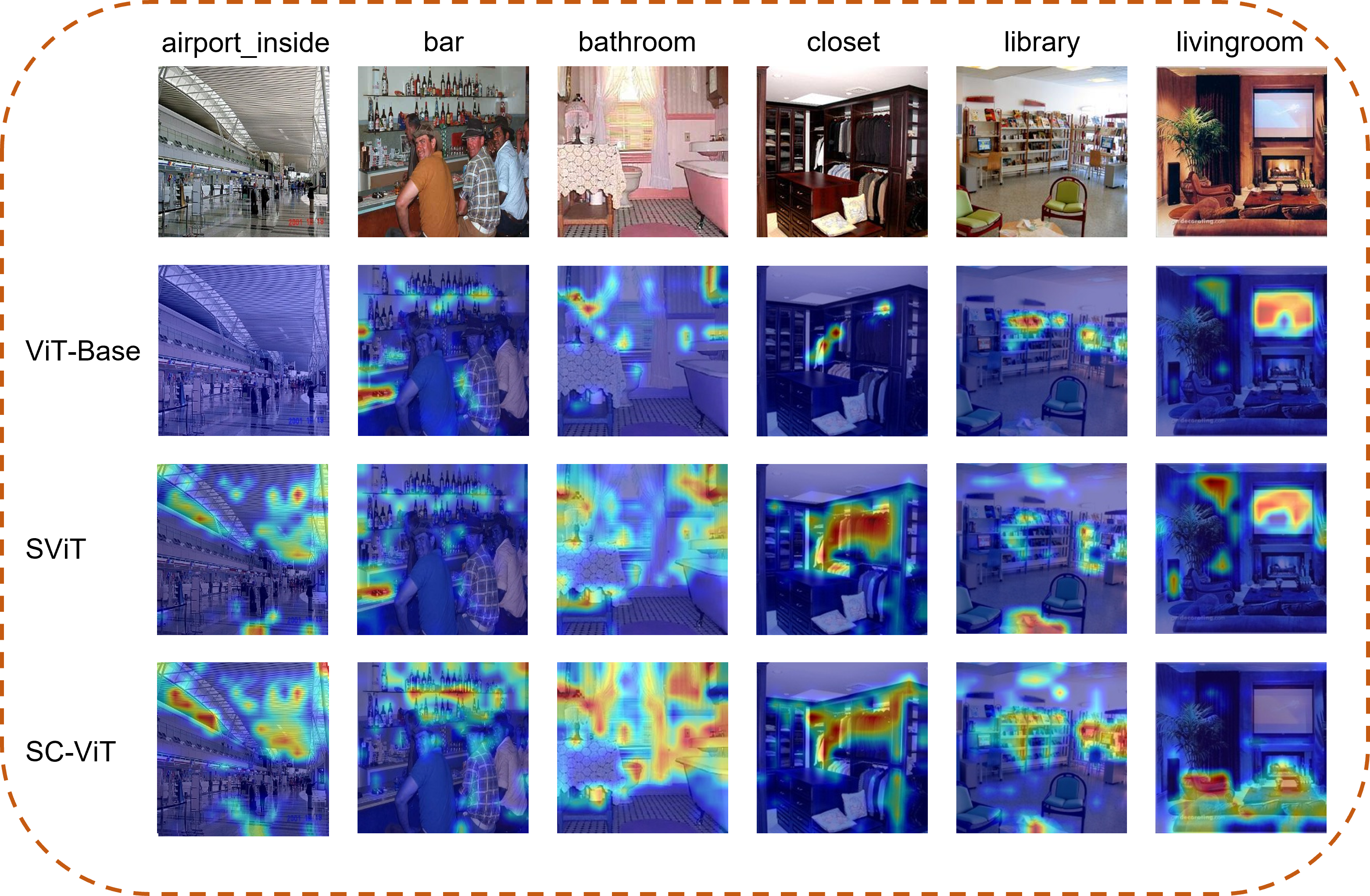}
  \caption{The class attention maps resulted from different networks for the MIT Indoor67 dataset.}
  \label{fig:cam}
\end{figure*}

\subsection{Network Visualizations}
We utilized Grad-CAM\cite{Selvaraju_2017_ICCV} to visualize various networks using images from the MIT Indoor67 validation set. Grad-CAM highlights the importance of features within the transformer block layer using gradients, clearly displaying the focused regions computed based on classes. By observing the areas deemed important by the network during scene prediction, we analyzed the features used in the network.

Figure \ref{fig:cam} presents sample results for the proposed ViT-Base, semantic ViT(SViT), and SC-ViT networks. Clearly, SViT, which incorporates semantic information, exhibits wider and more accurate scene coverage in the GradCAM mask\cite{Selvaraju_2017_ICCV} compared to ViT-Base. It illustrates the role of semantic information. Furthermore, SC-ViT demonstrates superior performance, indicating that its structural design could effectively extract and fuse semantic information and image features.

\subsection{Ablation Study and Evaluation}
In this section, we perform several ablation experiments on the MIT Indoor67 dataset to analyze the effectiveness of different approaches in 
integrating semantic information for multi-modal learning. 
These experiments provide insights into the impact of various factors on model performance while maintaining the consistent experimental settings with the previous sections.
\subsubsection{Alignment between Image and Semantic Information}
Table \ref{table2} reveals that unidirectional alignment from image to semantic information alone brings greater performance gains. 
Furthermore, incorporating feature-level alignment further enhances the model's performance.
\subsubsection{Structural Variations of the Semantic Transformer}
The experiments presented in Table \ref{table3} demonstrate that a more complex network does not necessarily lead to better performance.
\begin{table}[h]
        \caption{Ablation Results for Different Alignment Methods in the Contrastive Loss Function.}
        \label{table2}
        \begin{center}
                \begin{tabular}{ccccc}
                        \hline
                        $\textbf{sem$\rightarrow$image}$   & $\textbf{image$\rightarrow$sem}$ & $\textbf{cls}$ & $\textbf{features}$ &  $\textbf{Accuracy($\%$)}$ \\
                        \hline
                        $\surd$  &  $\surd$  & $\surd$ &     & 89.85 \\
                          & $\surd$  & $\surd$  & & 90.3 \\
                          $\surd$ &  & $\surd$ & &90.22 \\
                         &  $\surd$  & $\surd$ &  $\surd$   & $\textbf{90.60}$\\
                        \hline
                \end{tabular}
        \end{center}
\end{table}
Extracting semantic information using the original ViT architecture results in information degradation. 
Placing MHSA before CFFN for semantic feature extraction does not lead to favorable outcomes. 
The inclusion of dense connections was found to be advantageous in enhancing the representation of comprehensive information.

\begin{table}[h]
        \caption{Ablation Results for Different Semantic Transformer Architectures.}
        \label{table3}
        \begin{center}
                \begin{tabular}{cc}
                        \hline
                        $\textbf{The Structure of Semantic Transformer}$ & $\textbf{Accuracy($\%$)}$  \\
                        \hline
                        SViT(MHSA + FFN)      &   89.03 \\
                        DWConv3 + ReLU + Conv1  &  89.92  \\
                        Conv1 + DWConv3 + ReLU + Conv1  & 90.37 \\
                        DWConv3 + ReLU    &   $\textbf{90.60}$ \\
                        MHSA + CFFN(DWConv3 + ReLU)   &  90.45  \\
                        No Dense Connections  & 90.45 \\
                        \hline
                \end{tabular}       
        \end{center}
\end{table}

\section{Conclusion}
In this paper, we address the challenges of scene recognition by introducing the SC-ViT model, a novel multimodal network that harnesses the capabilities of Vision Transformer (ViT) and self-attention mechanism. By incorporating both RGB images and semantic information obtained through semantic segmentation, SC-ViT captures comprehensive visual and contextual cues, resulting in an improved scene representation.
Through the fusion of feature representations from RGB and semantic modalities via a contrastive learning framework, SC-ViT achieves effective cross-modal alignment, enhancing the model's performance in scene recognition. The experimental results on the MIT Indoor67 and SUN397 datasets provide compelling evidence of SC-ViT's superior performance compared to state-of-the-art methods.
This work not only advances the field of scene understanding but also sheds light on the potential of combining Vision Transformers with cross-modal alignment for various multimodal learning applications. Future research could explore further improvements and applications of SC-ViT in other vision tasks and domains.

\bibliographystyle{ieeetr}
\bibliography{ref.bib}
\end{document}